\documentclass{article}

\usepackage[dblblindworkshop, final]{neurips_2025}
\usepackage{graphicx}

\workshoptitle{Scaling Environments for Agents (SEA)}

\usepackage[utf8]{inputenc} 
\usepackage[T1]{fontenc}    
\usepackage{hyperref}       
\usepackage{url}            
\usepackage{xurl}           
\usepackage{booktabs}       
\usepackage{amsfonts}       
\usepackage{nicefrac}       
\usepackage{microtype}      
\usepackage{xcolor}         
\usepackage{amsmath}
\usepackage{amssymb} 
\usepackage[ruled,vlined,linesnumbered]{algorithm2e}

\newcommand{\githuburl}{https://github.com/ajayanilkumar/SEA-Stateful-Execution-Environment-for-Conversational-Big-Data-Analytics}
\newcommand{\hfurl}{https://huggingface.co/datasets/ajay-anil-kumar/Globo-Mart}

\title{SEA: Stateful Execution Environment for Conversational Big Data Analytics}

\author{%
  Rohit Kumar\thanks{Equal contribution.} \And Ajay Anil Kumar\footnotemark[1] \AND
  MiQ Digital, Bengaluru, India \\
  \texttt{\{rohit.kumar, ajay.kumar\}@miqdigital.com}
}

\begin{document}

\maketitle

\begin{abstract}
Large language model (LLM) agents are increasingly applied to data analytics, but existing systems often treat each user request independently, leading to inefficiency and fragmented multi-turn interactions. We argue that effective agents must operate within environments that encode the inherent structure of the domain. In the case of conversational big data analytics, this structure follows a predictable workflow—from data discovery to subsetting, analysis, and presentation. This reframes the agent’s role from complex, open-ended planning to a more tractable task: strategically selecting where to resume a structured process to maximize state reuse. To this end, we introduce the \textbf{Stateful Execution Environment (SEA)}, a framework that models this workflow as a directed acyclic graph and separates high-latency data subsetting from low-latency insight generation. A \textbf{dual-representation state model} enables the LLM-based planner to reason over lightweight symbolic summaries while execution operates over full computational artifacts. On the new \textbf{GloboMart} benchmark for conversational analytics, SEA achieves over 95\% planner accuracy, 84\% end-to-end correctness, and a 36\% reduction in latency for follow-up queries. Our results highlight a general design principle: structuring environments with workflow priors can make LLM agents more efficient, reliable, and transparent. Code is available at \url{\githuburl}, and the dataset and evaluation results at \url{\hfurl}.
\end{abstract}

\section{Introduction}

Large language models (LLMs) have recently enabled a new class of intelligent agents that can interact with software tools, data, and users through natural language \cite{wang2025large, schick2023toolformer}. A central insight from this line of work is that the design of the \emph{environment}—the context in which the agent perceives state, chooses actions, and receives feedback—plays a critical role in determining the agent's efficiency and reliability. While much effort has gone into scaling models and datasets, the question of how to design environments for domain-specific reasoning remains open.

One such domain where this question is particularly important is \textbf{conversational big data analytics}. Analysts often want to explore large and complex datasets using natural language, without needing to know database schemas or programming details. This goal has motivated work in natural language to SQL translation \cite{wang2019rat, lei2024spider, liu2025survey}, visualization generation \cite{dibia2023lida}, and interactive data exploration systems \cite{ding2023insightpilot, weng2024datalab}. These systems show strong results on individual tasks. However, the end-to-end workflow remains fragmented: finding the right tables, generating complex joins, performing localized analysis, and communicating insights are usually handled by separate tools, with no open-source unified framework that ties them together in a cohesive process.

Our work starts from a simple but important observation: the workflow of data analysis is not arbitrary. Unlike open-ended tool-using agents, where the sequence of actions must be discovered \cite{yang2023auto}, data analysis follows a \emph{predictable sequence of stages}: data discovery, data subsetting, localized analysis, and finally presentation of insights. We argue that by explicitly encoding this workflow into the environment, we can shift the agent’s role from complex workflow planning to the more tractable task of \emph{strategic optimization within a structured process}. This is the central thesis of our work. Essentially, for follow-up queries, the planner's prime objective becomes a \emph{node classification} problem: identifying the optimal point in the workflow to resume from, in order to maximize state reuse and ensure a fast, efficient conversation.

\begin{figure*}[t]
\centering
\includegraphics[width=\textwidth]{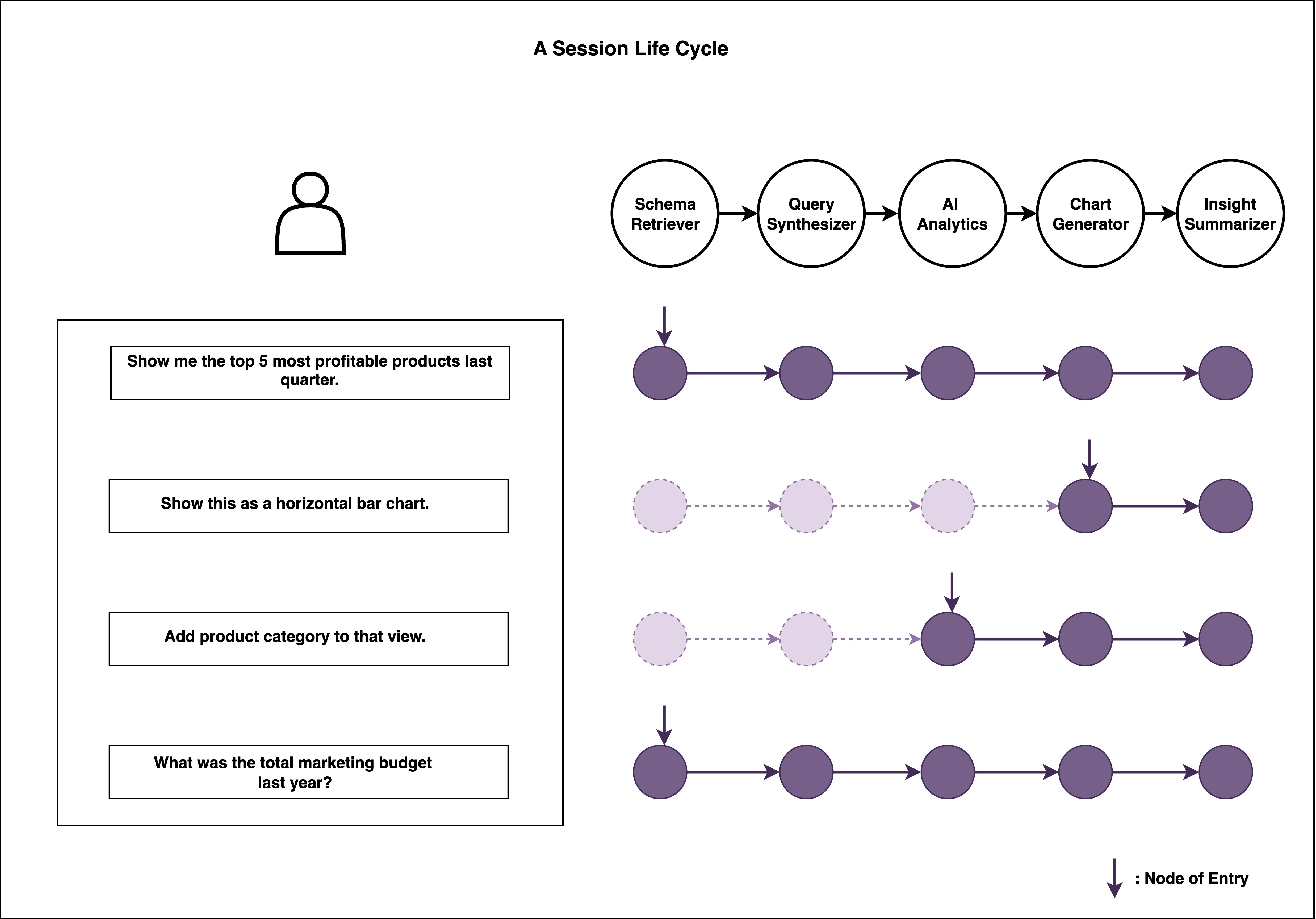}
\caption{A high-level overview of the Stateful Execution Environment (SEA). The agent interacts with a structured environment representing the data analysis workflow as a DAG. For follow-up queries, the Planner's primary role is to select the optimal entry-point node to resume execution, maximizing state reuse from the cached Main State DAG and avoiding redundant operations.}
\label{fig:hero}
\end{figure*}

To this end, we introduce the \textbf{Stateful Execution Environment (SEA)}, a framework for conversational big data analytics built around this principle (see Figure \ref{fig:hero} for a high-level overview). SEA represents the analytical workflow as a directed acyclic graph (DAG), where each node corresponds to a specialized tool (for discovery, SQL-based subsetting, Python-based analysis, and visualization) and the directed edges represent the immutable data dependencies between them. This structure deliberately separates the compute-heavy, high-latency stage of Data Subsetting from the fast, localized stage of Insight Generation. To make this state observable to the agent, we introduce a \textbf{dual-representation state design}: a \emph{Main State DAG} caches full computational results (e.g., large dataframes) for the tools to access within the action space, while a lightweight \emph{Summary DAG} provides compressed metadata to the LLM-based planner. The planner produces structured execution plans, while a deterministic executor enforces workflow consistency and parallelizes tasks in the action space. To support natural conversations, SEA also introduces a session lifecycle with explicit resets, preventing context drift while aligning with how analysts typically work (deep dive on one topic, then switch).

To study SEA, we curated a realistic, large-scale evaluation setting. We constructed an e-commerce dataset \textbf{GloboMart} with 8 tables (up to 6M rows and up to 14 columns each), designed to capture the challenges of big data analytics and follows the standard setup of e-commerce big data. On top of this, we built a benchmark of 70 conversational queries that include topic switches, complex joins, and multi-turn analysis. The field is increasingly recognizing that evaluating an agent based solely on final task success is an insufficient metric \cite{armony2025far}. Thus, we evaluate the system at multiple levels: (i) the Planner’s accuracy on the node classification task, (ii) the correctness of data discovery and join generation, and (iii) the end-to-end quality of system responses judged by human evaluators. Our evaluation confirms the efficacy of this structured approach: the agent's planner achieves over 95\% accuracy on its simplified task, while stateful execution leads to a 36\% reduction in average latency for follow-up queries. The code is available on GitHub,\footnote{\url{\githuburl}} and the dataset and benchmark results are on Hugging Face.\footnote{\url{\hfurl}}

\textbf{Our primary contributions are:}
\begin{itemize}
    \item We propose \textbf{SEA}, a structured environment that operationalizes the inherent workflow of data analytics, enabling more efficient and reliable agentic reasoning.
    \item We introduce a \textbf{dual-representation state DAG model}, balancing heavy computational state for execution with compressed symbolic state for planning.
    \item We provide a \textbf{large-scale dataset and conversational benchmark} tailored to big data analytics, supporting systematic evaluation of both agent-level planning and end-to-end system quality.
    \item We demonstrate through a multi-faceted evaluation that our structured environment enables an agent to achieve high accuracy on complex analytical dialogues.
\end{itemize}

By grounding agent design in the structure of the domain, our work highlights a general lesson: environments that encode workflow priors can lead to agentic systems that are not only more efficient, but also more transparent and reliable in practice.

\section{Related Work}
\label{sec:related_works}

This work intersects with agentic AI for data analytics, planning architectures, and state management in conversational systems. While significant progress has been made, challenges remain in creating agents that can efficiently and reliably conduct iterative, multi-turn data exploration.

\subsection{Agentic Architectures for Data Analytics}

The application of LLMs to data analysis has evolved from direct code generation \cite{chen2021evaluating} to agentic systems built on frameworks like LangChain \cite{Chase_LangChain_2022}. While versatile, these general-purpose agents often operate reactively, re-evaluating context on each turn, which is inefficient for structured, state-dependent analytical workflows.

A prominent agent architecture is the \textbf{ReAct} framework \cite{yao2023react}, which externalizes the agent's reasoning process via a Thought-Action-Observation loop. While this offers high transparency and is effective for dynamic tasks, its step-by-step deliberation incurs significant latency and token costs in more structured domains like data analysis.

To improve efficiency, the \textbf{Planner-Executor} model separates a high-level planner from a deterministic executor \cite{wang2023plan}. In this model, the planner typically must discover the entire workflow from scratch. An alternative approach, which we explore, is to provide the agent with a predefined workflow structure, shifting the planning task from open-ended generation to strategic selection within that structure.

\subsection{State Management as the Core Challenge}

The ephemeral context of LLMs makes robust state management a central challenge for any task requiring continuity, as interruptions can reset an agent's progress \cite{packer2023memgpt, shinn2023reflexion}. Stateful design patterns have emerged to address this, such as graph-based workflows that pass state objects between nodes \cite{langgraph}, or Finite State Machines (FSMs) that provide process grounding through explicit state transitions \cite{wu2024stateflow}.

A key distinction in this area is between \emph{process state}—the current step in an execution flow—and \emph{analytical state}, which is the evolving semantic context of an exploration (e.g., cumulative filters, transformations). While existing solutions primarily address the former, the latter is often left unstructured within conversational history, presenting a challenge for efficient, long-term reasoning in analytical dialogues.

\subsection{Core Capabilities for Data Interaction}

An effective data agent must wield a suite of specialized tools, whose state-of-the-art is continually advancing.

\paragraph{Text-to-SQL.} Accurate SQL generation over complex databases requires effective \textbf{schema linking} to provide the LLM with only the relevant schema subset \cite{li2024can, an2025ledd}. This is commonly solved with retrieval-based methods \cite{wu2024rb}, with advanced multi-hop techniques used to find relationships across disparate tables \cite{zhang2024murre}.

\paragraph{Data-to-Insight.} Communicating results involves \textbf{Data-to-Text} generation, where ensuring \emph{semantic fidelity} to the source data is a primary challenge \cite{harkous2020have}, or \textbf{Text-to-Visualization}. The dominant technique for visualization is prompting an LLM to generate executable plotting code \cite{dibia2023lida, weng2025insightlens}. The components in our proposed system build upon these state-of-the-art capabilities, integrating them into a managed, stateful environment.

\section{The SEA Methodology}
\label{sec:sea_methodology}

\begin{figure}[h]
  \centering
  \includegraphics[width=\columnwidth]{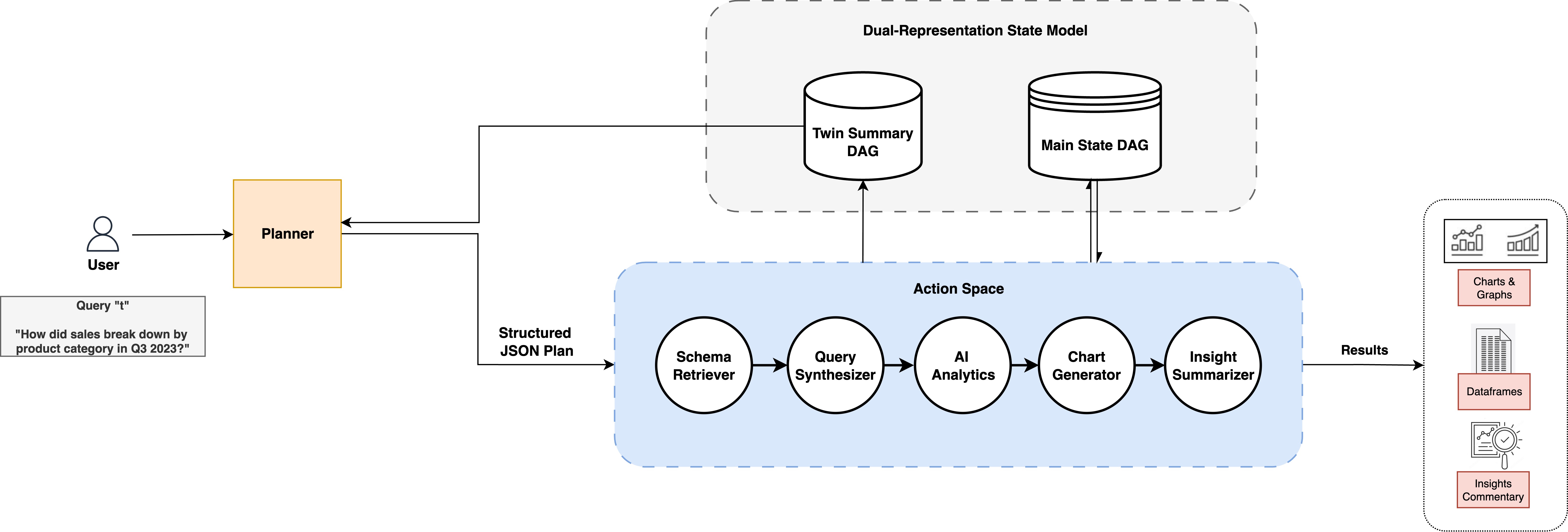}
  \caption{The SEA architecture. At turn $t$, the \textbf{Planner} receives user query $q_t$ and the lightweight Twin Summary DAG $S'_{t-1}$. It performs node classification to select an entry-point $v_{\text{entry}}$ and generates a plan $P_t$. The \textbf{Executor} then executes the plan, calling the necessary tools which access the heavy artifacts in the Main State DAG $S_{t-1}$. Each tool updates both state representations, producing the final state ($S_t$, $S'_t$) for the next turn.}
  \label{fig:architecture}
\end{figure}

The Stateful Execution Environment (SEA) is a specialized infrastructure designed to facilitate efficient, multi-turn agentic reasoning for complex data analytics. Our methodology is founded on the principle that by explicitly modeling the domain's inherent, predictable workflow structure, we can create a highly optimized environment. We formalize this workflow as a Stateful Execution Directed Acyclic Graph (DAG), which serves as the central state representation for our agent. This allows us to decompose the overall process into two distinct macro-stages: (1) large-scale, high-latency \textbf{Data Subsetting}, followed by (2) localized, low-latency \textbf{Insight Generation}. This process is operationalized by a Planner--Executor architecture, as illustrated in Figure \ref{fig:architecture}.

Having defined the environment's structure, we now formalize the agent's interaction with it through its three core components: the action space ($\mathcal{A}$), the state space ($\mathcal{S}$), and the core operational loop governed by the Planner ($\mathcal{P}$) and Executor ($\mathcal{X}$).

\subsection{The Action Space ($\mathcal{A}$): A Composable Analytics Toolset}
\label{ssec:action_space}

The agent's capabilities are materialized through the action space $\mathcal{A}$, a suite of five specialized, deterministic tools. These tools are the vertices of our workflow graph and are designed for fine-grained, collaborative execution.

\paragraph{\textbf{SchemaRetriever}} This tool initiates the workflow by mapping user intent to specific data tables. It operates a two-stage process: an offline semantic indexing step where enriched JSON table summaries are embedded into a vector database, and an online retrieve-and-rerank mechanism that uses dense retrieval followed by LLM-based reranking to return the precise set of tables required, critically enabling multi-table \texttt{JOIN} reasoning. The tool also returns a reasoning string to justify its chosen table names.

\paragraph{\textbf{QuerySynthesizer}} This tool executes the Data Subsetting macro-stage. It receives the table schemas from the \texttt{SchemaRetriever} and the user's intent from the Planner. It then generates and executes a complex SQL query against the data warehouse, returning a single, unified pandas DataFrame. With the collaboration of \texttt{SchemaRetriever}, it is also able to handle multi-table \texttt{JOIN} cases.

\paragraph{\textbf{AIAnalytics}} This tool begins the Localized Insight Generation macro-stage. It operates on the manageable DataFrame subset from the previous step, generating and executing pandas code to produce the final, user-facing analytical DataFrame.

\paragraph{\textbf{InsightSummarizer}} A data-to-text agent that ingests the final analyzed DataFrame and generates a concise, narrative summary of the key findings tailored to the user intent.

\paragraph{\textbf{ChartGenerator}} A code-generating agent that takes the final DataFrame's structured schema as input. It determines a suitable visualization type, then generates and executes Python code to render the chart.

\subsection{The State Space ($\mathcal{S}$): A Dual-Representation DAG}
\label{ssec:state_space}

The environment's state is encoded in a Stateful Execution Directed Acyclic Graph (DAG), $G=(V, E)$. For the conversational analytics task in our case, this is a 5-node linear graph: 
\texttt{SchemaRetriever} $\rightarrow$ \texttt{QuerySynthesizer} $\rightarrow$ \texttt{AIAnalytics} $\rightarrow$ \{\texttt{InsightSummarizer}, \texttt{ChartGenerator}\}. 
Vertices $V$ correspond to the tools in our action space, and directed edges $E$ represent the immutable data dependencies. To resolve the fundamental tension between the need for a rich, high-fidelity state and the context limitations of LLMs, we introduce a novel \textbf{Dual-Representation State Model}.

\paragraph{The Main State DAG ($S$)} This is the ground-truth state of the environment. Each vertex $v \in V$ caches the complete, computationally ``heavy'' artifact from its last execution---the full pandas DataFrame, the rendered image file. This state is exclusively accessed by the deterministic Executor and the tools themselves.

\paragraph{The Twin Summary DAG ($S'$)} This is a lightweight, symbolic representation of $S$, designed explicitly as the \textit{observation provided to the Planner Agent}. Each vertex in $S'$ stores high-signal, low-token metadata that proxies the Main State: the chosen table names along with a reasoning string for this choice, generated SQL and pandas code, and structured JSON schemas of intermediate DataFrames. This allows the Planner to reason about the environment's state without being inundated by raw data.

\subsection{The Core Operational Loop: Planner--Executor Interaction}
\label{ssec:operational_loop}

\begin{algorithm}[t]
\DontPrintSemicolon
\SetAlgoLined
\SetKwInOut{Input}{Input}
\SetKwInOut{Output}{Output}
\caption{SEA Planner--Executor Operational Loop}
\label{alg:sea}

\Input{Incoming stream of user queries $\{q_t\}_{t=1}^T$ (revealed sequentially)}
\Output{Per-turn analysis artifacts (summary + chart)}

Initialize Main State DAG $S_0$, Twin Summary DAG $S'_0$, Planner memory $M \gets \varnothing$\;

\For{each incoming query $q_t$}{
    Update Planner memory $M \gets M \cup \{q_t\}$\;

    \tcp{--- Planner Phase ---}
    $v_{\text{entry}} \gets \pi_{\text{select}}(S'_{t-1}, q_t, M)$\;
    $P_t \gets$ ordered JSON plan over subgraph $\mathcal{G}(v_{\text{entry}})$\;

    \tcp{--- State Carry-Forward ---}
    $S_t \gets S_{t-1}$;\quad $S'_t \gets S'_{t-1}$\;

    \tcp{--- Executor Phase ---}
    \For{tool $a \in P_t$}{
        Execute $a$ deterministically with parameters\;
        $S_t[v_a] \gets \text{artifact}(a)$\;
        $S'_t[v_a] \gets \text{metadata}(a)$\;
    }

    \tcp{--- Session Lifecycle Check ---}
    \If{$v_{\text{entry}} = v_0$ \tcp*{root node, \texttt{SchemaRetriever}}}{
        \tcp{topic switch detected $\rightarrow$ start new session}
        Reset $S_t, S'_t \gets \varnothing$\;
        Reset $M \gets \{q_t\}$ \tcp*{memory primed with current query}
    }
}
\end{algorithm}

\noindent\textit{Remark.} When $v_{\text{entry}}=v_0$, the purge clears stale artifacts but does not invalidate $P_t$: the plan is specified relative to the root and depends only on $(q_t, M)$ and the fixed DAG structure, not on previous heavy artifacts. The triggering query $q_t$ also seeds the new session memory, ensuring the Planner never operates from an empty context.

The interaction between the agent and the environment is governed by this operational loop. The Planner ($\mathcal{P}$) is stochastic and exploratory; the Executor ($\mathcal{X}$) is deterministic and state-updating. This separation guarantees both flexibility in planning and reliability in execution.

\paragraph{The Planner Agent ($\mathcal{P}$)} The Planner is an LLM-based agent whose primary task is reframed from workflow discovery to strategic path optimization. We model this as a \textbf{node classification} problem. At each conversational turn $t$, the Planner's policy, $\pi$, takes the user query $q_t$, the Twin Summary DAG $S'_{t-1}$, and the session memory $M$ to select an optimal \textit{entry-point} vertex, $v_{\text{entry}} \in V$:
\begin{equation}
    v_{\text{entry}} = \pi_{\text{select}}(S'_{t-1}, q_t, M).
\end{equation}
This vertex represents the earliest stage in the workflow whose state is invalidated by the new query. The Planner then generates an \textit{ordered} JSON plan, $P_t$, for subgraph execution starting from $v_{\text{entry}}$, including contextually enriched parameters for each tool.

\paragraph{The Deterministic Executor ($\mathcal{X}$)} The Executor functions as the state transition mechanism of the environment. It receives the plan from $\mathcal{P}$ and deterministically executes the specified tool sequence. For each tool call, it updates both the Main State DAG ($S_t$) with the heavy artifact and the Twin Summary DAG ($S'_t$) with its corresponding metadata. The Executor also manages control flow, such as the parallel execution of the \texttt{ChartGenerator} and \texttt{InsightSummarizer}.

\subsection{Context and Memory: A Session-Lifecycle Approach}
\label{ssec:memory}

SEA employs a \textbf{session-based memory lifecycle}, a deliberate design choice that diverges from generic, infinite-context mechanisms. Generalist methods, such as retrieval over full conversational history, risk introducing context drift and semantic ambiguity when applied to the precise, state-dependent nature of data analysis, where remnants of a prior, unrelated analysis can degrade planning accuracy.

Our session-lifecycle approach, formalized in the final block of Algorithm \ref{alg:sea}, provides a robust solution. A session is defined as a continuous dialogue on a single analytical topic. The Planner's memory ($M$) within a session is limited to the user's raw query history, used for contextual enrichment. When the Planner identifies a query as a complete topic switch---a decision materialized when it selects the initial node of the DAG as its entry-point ($v_{\text{entry}} = v_0$)---it triggers a \textbf{purge event}. The entire state, including both DAG representations ($S$ and $S'$) and the Planner's internal memory ($M$), is reset.

This design represents a principled trade-off. We sacrifice zero-shot state reuse for cross-topic comparisons, which must be handled as new sessions. In return, we gain a robust, self-cleaning memory system that entirely prevents context pollution and ensures planning reliability across long-running interactions, aligning with the observed ``deep dive then switch'' workflow of human data analysts.

Details on system implementation have been provided in Appendix~\ref{app:implementation}.

\section{The GloboMart Benchmark Environment}
\label{sec:globomart_benchmark}

To rigorously evaluate SEA's multi-turn, join-heavy reasoning capabilities, we developed the \textbf{GloboMart} benchmark, as existing datasets lack the necessary conversational depth and schematic complexity. The environment features a synthetic but realistic e-commerce data warehouse with 8 interconnected tables (up to 6M rows each) structured in a join-heavy \textbf{star schema}, an industry standard for analytics.

Complementing the data, we curated a benchmark of \textbf{70 conversational queries} structured as multi-turn dialogues. These are designed to probe key capabilities, including an agent's ability to handle complex multi-table joins, reuse state efficiently in follow-ups, and manage memory during abrupt topic switches. A detailed description of the dataset architecture and the benchmark are provided in Appendix~\ref{app:globomart} and released publicly on Hugging Face (\url{\hfurl}).

\section{Evaluation}
\label{sec:evaluation}

To assess the efficacy of the SEA framework, we conduct a comprehensive, multi-level evaluation on our new GloboMart benchmark. Due to the absence of publicly available, end-to-end conversational analytics systems that perform both data discovery and insight generation over large data warehouses, a direct comparative baseline is not feasible. Therefore, we adopt a rigorous intrinsic evaluation methodology, designed to answer three core questions: (1) Does the Planner Agent reason correctly by selecting the optimal execution path? (2) Are the system's key components and final output accurate and efficient? (3) What does the Planner's dynamic behavior look like in a real conversation?

\subsection{Planner Performance: Entry-Point Classification and Path Fidelity}
\label{ssec:planner_evaluation}

Our central thesis is that SEA reframes the Planner's task into a strategic node classification problem. We evaluate this directly by analyzing the execution plans generated by the Planner against manually annotated ground-truth plans for each of our 70 benchmark queries.

\paragraph{Entry-Point Accuracy} We treat the selection of the first tool in the plan as a direct measure of the Planner's success at the node classification task. The accuracy is measured as the percentage of queries where the Planner's chosen entry-point action exactly matches the ground truth.

\paragraph{Path Fidelity} To measure the overall alignment of the generated plan's reasoning trajectory with the ground truth, we compute the normalized Levenshtein distance. This metric captures the total misalignment by calculating the minimum number of single-token edits (insertions, deletions, or substitutions) required to change one sequence into the other. For two tool call sequences $P_i$ and $P^*_i$ of lengths $m$ and $n$, the Levenshtein distance $L(P_i, P^*_i)$ is formally defined as:
\begin{equation}
L_{i,j} = \begin{cases}
    \max(i, j) & \text{if } \min(i, j) = 0, \\
    \min \begin{cases}
        L_{i-1, j} + 1 \\
        L_{i, j-1} + 1 \\
        L_{i-1, j-1} + \mathbb{I}(P_i[i] \neq P^*_i[j])
    \end{cases} & \text{otherwise.}
\end{cases}
\end{equation}
We report the normalized distance, $L(P_i, P^*_i) / \max(m, n)$, to account for varying plan lengths.

\subsection{Task Success and System Efficiency}
\label{ssec:task_success}

We evaluate the accuracy of a critical component and the final system output using a strict, binary classification (pass/fail) approach, complemented by an analysis of conversational latency.

\paragraph{Schema Retrieval Accuracy} The ability of the \texttt{SchemaRetriever} to identify the correct set of tables is a prerequisite for generating correct joins. We evaluate this as a binary task: a 'pass' is awarded only if the set of table names returned by the tool \emph{exactly} matches the ground-truth set required to answer the query.

\paragraph{Final Output Correctness} The end-to-end system response for each of the 70 queries was independently judged by two expert data analysts. A response is marked as a 'pass' only if both analysts agreed that the final artifacts (DataFrame, visualization, and commentary) were entirely correct and fulfilled the user's intent. Any error, including minor miscalculations or misleading commentary, resulted in a 'fail'.

\paragraph{Conversational Latency} Beyond correctness, a key measure of success for a conversational system is its interactive performance. To demonstrate the practical efficiency gains from our stateful architecture, we present illustrative latency measurements for fresh queries versus stateful follow-up queries. This analysis quantifies the significant reduction in response time achieved by bypassing the expensive Data Subsetting stage on follow-up queries.

\subsection{Qualitative Analysis of Planner Behavior}
\label{ssec:qualitative_analysis}

To provide an intuitive, qualitative understanding of the Planner's dynamic path selection in a multi-turn dialogue, we refer to the visualization presented in Figure~\ref{fig:hero}. This figure renders the execution paths chosen by the Planner for a representative 4-query conversational slice from our benchmark (one initial query and three subsequent follow-ups). It offers a clear demonstration of the "multi-port entry" mechanism in action, showing how the Planner intelligently reuses state by initiating subsequent executions at deeper nodes in the DAG (as conceptualized in Figure \ref{fig:architecture}), thereby avoiding redundant computation. The complete, annotated evaluation benchmark is available at \url{\hfurl}.

\section{Results and Discussion}
\label{sec:results}

Our evaluation demonstrates the effectiveness of the SEA framework across planner performance, component accuracy, and system efficiency. The key quantitative results on the GloboMart benchmark are summarized in Table~\ref{tab:results}.

\begin{table}[h]
\caption{Quantitative evaluation results on the GloboMart benchmark. Planner performance is measured by its ability to select the correct entry-point and follow the optimal execution path. System accuracy is evaluated on the critical schema retrieval step and the end-to-end output. Latency figures highlight the efficiency gains from state reuse.}
\label{tab:results}
\centering
\begin{tabular}{@{}llr@{}}
\toprule
\textbf{Category} & \textbf{Metric} & \textbf{Score} \\
\midrule
\multicolumn{3}{l}{\textit{Planner Performance}} \\
& Entry-Point Accuracy & 95.65\% \\
& Path Fidelity (1 - Norm. Levenshtein) & 92.68\% \\
\addlinespace
\multicolumn{3}{l}{\textit{System Accuracy \& Component-Level Success}} \\
& Schema Retrieval Accuracy & 84.06\% \\
& Final Output Correctness (Human Eval) & 84.06\% \\
\addlinespace
\multicolumn{3}{l}{\textit{System Efficiency}} \\
& Avg. Latency (Fresh Query) & 53.40 s \\
& Avg. Latency (Stateful Follow-up) & 34.10 s \\
\bottomrule
\end{tabular}
\end{table}

The results strongly support our central thesis. The Planner achieves \textbf{95.65\% accuracy} in the entry-point classification task, indicating that it can reliably identify the optimal point to resume the workflow. High path fidelity (92.68\%) further confirms that once the entry-point is chosen, the subsequent plan generation is robust. This validates our approach of simplifying the agent's task from open-ended planning to strategic node selection within a structured environment.

The end-to-end system achieves a final correctness of \textbf{84.06\%} under strict human evaluation. Crucially, this is identical to the Schema Retrieval Accuracy. This alignment reveals that the primary bottleneck and source of failure is the initial data discovery step. When the \texttt{SchemaRetriever} correctly identifies the required tables, the downstream deterministic tools (\texttt{QuerySynthesizer}, \texttt{AIAnalytics}) are highly reliable in executing the correct logic.

The practical benefit of SEA's stateful design is evident in the latency metrics. Stateful follow-up queries bypass the high-latency Data Subsetting stage, where the \texttt{QuerySynthesizer}'s \textbf{server call to the big data backend consumes the most time}. As illustrated in the example in Figure~\ref{fig:convo_example}, this state reuse can lead to dramatic performance gains. The follow-up query, which enters the DAG at a later stage, achieves a \textbf{70.7\% reduction in response time}, which is critical for maintaining a fluid, interactive conversational experience.

\begin{figure}[h]
\centering
\caption{A conversational example illustrating latency reduction via state reuse. \textbf{Query 1} initiates a new analysis, running the full DAG and incurring high latency from the data subsetting call. \textbf{Query 2}, a direct follow-up, reuses the cached DataFrame, entering the DAG at a later stage (\texttt{AIAnalytics}) and achieving a 70.7\% reduction in response time.}
\label{fig:convo_example}
\vspace{0.5em}
\begin{tabular}{|p{0.7\columnwidth}r|}
\hline
\textbf{Query} & \textbf{Latency} \\
\hline
\texttt{1. What was the total marketing budget last year?} & 59.96 s \\
\texttt{2. Compare budget to total spend by channel.} & 17.57 s \\
\hline
\end{tabular}
\end{figure}

\section{Conclusion}
\label{sec:conclusion}

In this work, we introduced SEA, a stateful execution environment designed to address the challenges of efficiency and reliability in conversational big data analytics. By modeling the analytical workflow as a structured DAG and introducing a dual-representation state model, SEA reframes the agent's planning challenge into a more robust node classification task. This structured approach deliberately separates high-latency data subsetting from low-latency insight generation, enabling efficient state reuse across conversational turns.

Our evaluation on the newly created GloboMart benchmark demonstrates the efficacy of this approach. The SEA planner achieved 95.65\% accuracy in selecting the correct workflow entry-point, resulting in high end-to-end task success and a dramatic reduction in conversational latency for follow-up queries. These results highlight a broader principle for agent design: structuring the environment with domain-specific priors is a powerful mechanism for improving agent performance and reliability, shifting the burden from pure LLM reasoning to strategic optimization within a well-defined process.

While effective, our work has limitations that suggest avenues for future research. The current workflow DAG is static; future systems could learn or dynamically construct these graphs to handle more varied analytical tasks. Our session-based memory model prevents context drift but limits cross-topic reasoning, pointing towards a need for more advanced memory architectures. Finally, with schema retrieval identified as the primary performance bottleneck, targeted improvements in this area represent a clear path toward even higher system accuracy. We believe that further research into co-designing agents and their environments will be critical to unlocking the full potential of LLM-based systems.

\bibliographystyle{abbrvnat}
\bibliography{main}  

@article{lei2024spider,
  title={Spider 2.0: Evaluating language models on real-world enterprise text-to-sql workflows},
  author={Lei, Fangyu and Chen, Jixuan and Ye, Yuxiao and Cao, Ruisheng and Shin, Dongchan and Su, Hongjin and Suo, Zhaoqing and Gao, Hongcheng and Hu, Wenjing and Yin, Pengcheng and others},
  journal={arXiv preprint arXiv:2411.07763},
  year={2024}
}

@article{wang2019rat,
  title={Rat-sql: Relation-aware schema encoding and linking for text-to-sql parsers},
  author={Wang, Bailin and Shin, Richard and Liu, Xiaodong and Polozov, Oleksandr and Richardson, Matthew},
  journal={arXiv preprint arXiv:1911.04942},
  year={2019}
}

@article{liu2025survey,
  title={A Survey of Text-to-SQL in the Era of LLMs: Where are We, and Where are We Going?},
  author={Liu, Xinyu and Shen, Shuyu and Li, Boyan and Ma, Peixian and Jiang, Runzhi and Zhang, Yuxin and Fan, Ju and Li, Guoliang and Tang, Nan and Luo, Yuyu},
  journal={IEEE Transactions on Knowledge and Data Engineering},
  year={2025},
  publisher={IEEE}
}

@article{weng2024datalab,
  title={DataLab: A Unified Platform for LLM-Powered Business Intelligence},
  author={Weng, Luoxuan and Tang, Yinghao and Feng, Yingchaojie and Chang, Zhuo and Chen, Peng and Chen, Ruiqin and Feng, Haozhe and Hou, Chen and Huang, Danqing and Li, Yang and others},
  journal={arXiv preprint arXiv:2412.02205},
  year={2024}
}

@inproceedings{ding2023insightpilot,
  title={{InsightPilot}: An {LLM}-Empowered Automated Data Exploration System},
  author={Ma, Pingchuan and Ding, Rui and Wang, Shuai and Han, Shi and Zhang, Dongmei},
  booktitle={Proceedings of the 2023 Conference on Empirical Methods in Natural Language Processing: System Demonstrations},
  pages={346--352},
  year={2023}
}

@misc{google2024gemini,
  author       = {{Google}},
  title        = {{Gemini Language Model}},
  year         = {2024},
  howpublished = {\url{https://deepmind.google/technologies/gemini/}},
  note         = {Accessed: 2025-04-16}
}

@article{dibia2023lida,
  title={LIDA: A tool for automatic generation of grammar-agnostic visualizations and infographics using large language models},
  author={Dibia, Victor},
  journal={arXiv preprint arXiv:2303.02927},
  year={2023}
}

@article{wang2025large,
  title={Large language model-based data science agent: A survey},
  author={Wang, Peiran and Yu, Yaoning and Chen, Ke and Zhan, Xianyang and Wang, Haohan},
  journal={arXiv preprint arXiv:2508.02744},
  year={2025}
}

@article{armony2025far,
  title={How Far Are LLMs from Symbolic Planners? An NLP-Based Perspective},
  author={Armony, Ma'ayan and Mero{\~n}o-Pe{\~n}uela, Albert and Canal, Gerard},
  journal={arXiv preprint arXiv:2508.01300},
  year={2025}
}

@article{chen2021evaluating,
  title={Evaluating large language models trained on code},
  author={Chen, Mark and Tworek, Jerry and Jun, Heewoo and Yuan, Qiming and Pinto, Henrique Ponde De Oliveira and Kaplan, Jared and Edwards, Harri and Burda, Yuri and Joseph, Nicholas and Brockman, Greg and others},
  journal={arXiv preprint arXiv:2107.03374},
  year={2021}
}

@software{Chase_LangChain_2022,
author = {Chase, Harrison},
month = oct,
title = {{LangChain}},
url = {https://github.com/langchain-ai/langchain},
year = {2022}
}

@inproceedings{yao2023react,
  title={React: Synergizing reasoning and acting in language models},
  author={Yao, Shunyu and Zhao, Jeffrey and Yu, Dian and Du, Nan and Shafran, Izhak and Narasimhan, Karthik and Cao, Yuan},
  booktitle={International Conference on Learning Representations (ICLR)},
  year={2023}
}

@article{wang2023plan,
  title={Plan-and-solve prompting: Improving zero-shot chain-of-thought reasoning by large language models},
  author={Wang, Lei and Xu, Wanyu and Lan, Yihuai and Hu, Zhiqiang and Lan, Yunshi and Lee, Roy Ka-Wei and Lim, Ee-Peng},
  journal={arXiv preprint arXiv:2305.04091},
  year={2023}
}

@article{packer2023memgpt,
  title={{MemGPT}: Towards {LLMs} as Operating Systems},
  author={Packer, Charles and Wooders, Sarah and Lin, Kevin and Fang, Vivian and Patil, Shishir G. and Stoica, Ion and Gonzalez, Joseph E.},
  journal={arXiv preprint arXiv:2310.08560},
  year={2023}
}

@inproceedings{shinn2023reflexion,
  title={Reflexion: Language agents with verbal reinforcement learning},
  author={Shinn, Noah and Cassano, Federico and Gopinath, Ashwin and Narasimhan, Karthik and Yao, Shunyu},
  booktitle={Advances in Neural Information Processing Systems},
  volume={36},
  year={2023}
}

@article{li2024can,
  title={Can llm already serve as a database interface? a big bench for large-scale database grounded text-to-sqls},
  author={Li, Jinyang and Hui, Binyuan and Qu, Ge and Yang, Jiaxi and Li, Binhua and Li, Bowen and Wang, Bailin and Qin, Bowen and Geng, Ruiying and Huo, Nan and others},
  journal={Advances in Neural Information Processing Systems},
  volume={36},
  year={2024}
}

@article{an2025ledd,
  title={LEDD: large language model-empowered data discovery in data lakes},
  author={An, Qi and Ying, Chihua and Zhu, Yuqing and Xu, Yihao and Zhang, Manwei and Wang, Jianmin},
  journal={arXiv preprint arXiv:2502.15182},
  year={2025}
}

@article{wu2024rb,
  title={Rb-sql: A retrieval-based llm framework for text-to-sql},
  author={Wu, Zhenhe and Li, Zhongqiu and Zhang, Jie and Li, Mengxiang and Zhao, Yu and Fang, Ruiyu and He, Zhongjiang and Li, Xuelong and Li, Zhoujun and Song, Shuangyong},
  journal={arXiv preprint arXiv:2407.08273},
  year={2024}
}

@article{zhang2024murre,
  title={MURRE: Multi-Hop Table Retrieval with Removal for Open-Domain Text-to-SQL},
  author={Zhang, Xuanliang and Wang, Dingzirui and Dou, Longxu and Zhu, Qingfu and Che, Wanxiang},
  journal={arXiv preprint arXiv:2402.10666},
  year={2024}
}

@article{weng2025insightlens,
  title={InsightLens: Augmenting LLM-Powered Data Analysis with Interactive Insight Management and Navigation},
  author={Weng, Luoxuan and Wang, Xingbo and Lu, Junyu and Feng, Yingchaojie and Liu, Yihan and Feng, Haozhe and Huang, Danqing and Chen, Wei},
  journal={IEEE Transactions on Visualization and Computer Graphics},
  year={2025},
  publisher={IEEE}
}

@article{harkous2020have,
  title={Have your text and use it too! end-to-end neural data-to-text generation with semantic fidelity},
  author={Harkous, Hamza and Groves, Isabel and Saffari, Amir},
  journal={arXiv preprint arXiv:2004.06577},
  year={2020}
}

@article{wu2024stateflow,
  title={Stateflow: Enhancing llm task-solving through state-driven workflows},
  author={Wu, Yiran and Yue, Tianwei and Zhang, Shaokun and Wang, Chi and Wu, Qingyun},
  journal={arXiv preprint arXiv:2403.11322},
  year={2024}
}

@misc{langgraph,
  author       = {{LangChain Team}},
  title        = {LangGraph},
  year         = {2024},
  publisher    = {LangChain},
  howpublished = {\url{https://github.com/langchain-ai/langgraph}},
  note         = {Accessed: 2025-09-03}
}

@article{schick2023toolformer,
  title={Toolformer: Language models can teach themselves to use tools},
  author={Schick, Timo and Dwivedi-Yu, Jane and Dess{\`\i}, Roberto and Raileanu, Roberta and Lomeli, Maria and Hambro, Eric and Zettlemoyer, Luke and Cancedda, Nicola and Scialom, Thomas},
  journal={Advances in Neural Information Processing Systems},
  volume={36},
  pages={68539--68551},
  year={2023}
}

@article{yang2023auto,
  title={Auto-gpt for online decision making: Benchmarks and additional opinions},
  author={Yang, Hui and Yue, Sifu and He, Yunzhong},
  journal={arXiv preprint arXiv:2306.02224},
  year={2023}
}

@misc{fastapi,
  author       = {Ramírez, Sebastián},
  title        = {FastAPI},
  year         = {2018},
  publisher    = {GitHub},
  howpublished = {\url{https://github.com/tiangolo/fastapi}},
  note         = {Accessed: 2025-09-03}
}

@misc{uvicorn,
  author       = {{Encode}},
  title        = {Uvicorn},
  year         = {2018},
  publisher    = {GitHub},
  howpublished = {\url{https://github.com/encode/uvicorn}},
  note         = {Accessed: 2025-09-03}
}

@article{reimers2019sentence,
  title={Sentence-bert: Sentence embeddings using siamese bert-networks},
  author={Reimers, Nils and Gurevych, Iryna},
  journal={arXiv preprint arXiv:1908.10084},
  year={2019}
}

@misc{chromadb,
  author       = {{Chroma}},
  title        = {Chroma DB},
  year         = {2023},
  publisher    = {GitHub},
  howpublished = {\url{https://github.com/chroma-core/chroma}},
  note         = {Accessed: 2025-09-03}
}

@misc{awss3,
  author       = {{Amazon Web Services}},
  title        = {Amazon S3 (Simple Storage Service)},
  year         = {2025},
  howpublished = {\url{https://aws.amazon.com/s3/}},
  note         = {Service first launched in 2006. Accessed: 2025-09-03}
}

@misc{unitycatalog,
  author       = {{Databricks}},
  title        = {Unity Catalog},
  year         = {2025},
  howpublished = {\url{https://www.databricks.com/product/unity-catalog}},
  note         = {Accessed: 2025-09-03}
}


\appendix

\section*{Appendices}

\section{System Implementation Setup Details}
\label{app:implementation}

We instantiated the SEA methodology into a concrete system for empirical validation. The core components were implemented using the following configuration:

\paragraph{LLM Configuration} We employed a two-tiered model strategy to balance reasoning capability with latency. For the strategic, high-level reasoning required by the \textit{Planner Agent} ($\mathcal{P}$), we use the Gemini Pro model \cite{google2024gemini}. For the more constrained, latency-sensitive tasks performed by the individual tools---including the reranking in \texttt{SchemaRetriever} and the code generation in \texttt{QuerySynthesizer} and \texttt{AIAnalytics}---we utilize the lightweight Gemini Flash model.

\paragraph{Infrastructure} The action space $\mathcal{A}$ is realized as a suite of microservices. Each tool is exposed as a distinct API endpoint, developed with FastAPI and served by Uvicorn \cite{fastapi, uvicorn}. The semantic indexing for the \texttt{SchemaRetriever} is implemented using ChromaDB as the vector store \cite{chromadb}, populated with embeddings generated by a Sentence Transformers model \cite{reimers2019sentence}. For our research prototype, the Main State ($S$) and Twin Summary ($S'$) DAGs are managed in-memory as Python dictionaries.

\paragraph{Data Backend} The GloboMart dataset is stored as Parquet files on AWS S3 \cite{awss3}, and is accessed for real-time querying via a Databricks environment configured with Unity Catalog \cite{unitycatalog}. The final user-facing conversational interface is also exposed as an API endpoint. The complete codebase is available at \url{\githuburl}.

\section{The GloboMart Analytics Dataset \& Conversational Query Set}
\label{app:globomart}

This appendix provides a comprehensive guide to the GloboMart benchmark environment, which was created to rigorously evaluate conversational data analysis systems. The environment consists of a large-scale, realistic e-commerce data warehouse and a corresponding set of 70 multi-turn conversational queries. The dataset is available at \url{\hfurl}.

\subsection{Part 1: The GloboMart Data Warehouse}

\paragraph{Business Context \& Narrative}
GloboMart is a fictional global retailer with five years of simulated operations. The dataset captures the entire customer journey, enabling analysis across marketing, web engagement, sales, and fulfillment. It is designed to answer business questions such as campaign effectiveness (\texttt{Dim\_Marketing}, \texttt{Fact\_Web\_Analytics}), user behavior on the website (\texttt{Fact\_Web\_Analytics}), drivers of profitability (\texttt{Fact\_Sales}), and supply chain efficiency (\texttt{Dim\_Shipments}).

\paragraph{Generation Methodology}
The dataset was programmatically generated using a Python-based simulation engine to ensure temporal consistency and analytical depth. The simulation logic, which ran day-by-day over a five-year period, injected realistic business patterns:
\begin{itemize}
    \item \textbf{Seasonality:} Sales volumes for relevant product categories (e.g., 'Electronics') were increased in corresponding quarters (e.g., Q4).
    \item \textbf{Event-Driven Spikes:} Sales were multiplied on weekends and holidays.
    \item \textbf{Customer Popularity:} A power-law distribution ensures a realistic concentration of sales among a small number of customers and products.
    \item \textbf{Correlated Events:} Website conversion events are directly linked to transactional records in \texttt{Fact\_Sales}.
\end{itemize}

\paragraph{Schema Architecture: The Star Schema}
The data warehouse employs a classic star schema, optimized for high-performance analytical queries. This join-heavy architecture features central Fact tables surrounded by descriptive Dimension tables.

\begin{figure}[h!]
    \centering
     \includegraphics[width=0.8\textwidth]{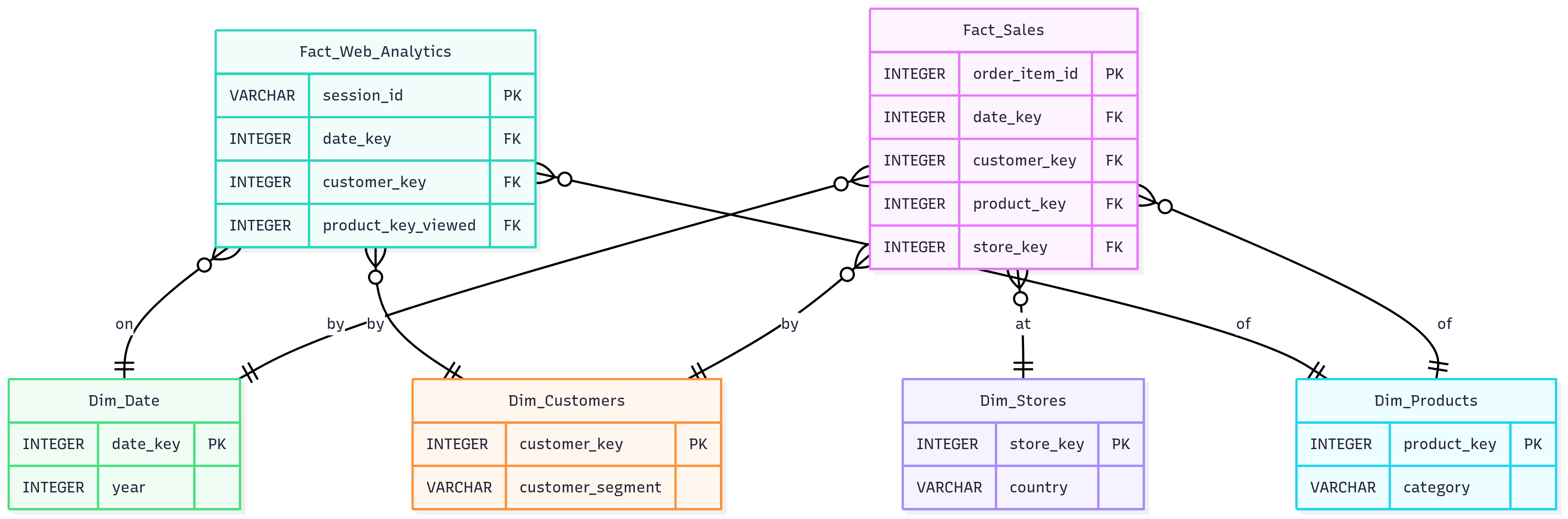}
    \caption{The star schema of the GloboMart data warehouse. Central fact tables (\texttt{Fact\_Sales}, \texttt{Fact\_Web\_Analytics}) are linked to surrounding main dimension tables that provide descriptive context. Remaining two are similarly linked.}
    \label{fig:er_diagram}
\end{figure}

\subsection{Part 2: The Conversational Query Set}
The benchmark contains 70 queries structured into conversational sessions to test a system's ability to manage context, handle ambiguity, and reuse results.

\paragraph{Join Complexity} The query set intentionally tests performance on joins of varying complexity.
\begin{itemize}
    \item \textbf{Single-Table Queries:} e.g., "What is the average session duration?"
    \item \textbf{Two-Table Joins:} e.g., "What were the total sales by product category?"
    \item \textbf{Three/Four-Table Joins:} e.g., "What was the total profit from `High-Value' customers in `India' last quarter?"
\end{itemize}

\paragraph{Multi-Turn Conversational Flows} Queries are grouped to mimic natural data exploration.
\begin{itemize}
    \item \textbf{Drill-Downs:} A user starts broad and gets more specific. (e.g., "Total sales last year" $\rightarrow$ "...broken down by country" $\rightarrow$ "...just for `Electronics'.")
    \item \textbf{Topic Switches:} A user finishes one line of inquiry and starts a new one, testing the session lifecycle. (e.g., "Thanks for the sales data. Now show me marketing campaign performance.")
\end{itemize}

\paragraph{Diverse Analytical Intent \& Output} The phrasing of queries is designed to elicit a wide range of analytical outputs and test presentation capabilities.
\begin{itemize}
    \item \textbf{Analysis Types:} Queries cover trend analysis, comparative analysis, and hypothetical scenarios.
    \item \textbf{Output Formats:} Phrasing prompts for various outputs including KPI cards, data tables, natural language summaries, and diverse chart types (bar, line, geographic maps).
    \item \textbf{Ambiguity and Corrections:} The benchmark includes natural language phenomena like ambiguous requests ("show me top products") and user corrections ("sorry, I meant...").
\end{itemize}


\end{document}